%% file: main.tex
\documentclass{article}

\usepackage{microtype}
\usepackage{graphicx}
\usepackage{subcaption}
\usepackage{booktabs} 
\usepackage{tabularx}
\usepackage{pdfcomment}
\usepackage{enumitem}
\usepackage{hyperref}

\usepackage[preprint]{icml2026}
\makeatletter
\renewcommand{\ICML@preprint}{\textit{Preprint. December 16, 2026.}}
\makeatother
\hypersetup{pdfsubject={}}

\usepackage{amsmath}
\usepackage{amssymb}
\usepackage{mathtools}
\usepackage{amsthm}

\usepackage[capitalize,noabbrev]{cleveref}
\crefname{conjecture}{Conjecture}{Conjectures}

\theoremstyle{plain}
\newtheorem{theorem}{Theorem}[section]
\newtheorem{proposition}[theorem]{Proposition}
\newtheorem{lemma}[theorem]{Lemma}
\newtheorem{corollary}[theorem]{Corollary}
\theoremstyle{definition}

\theoremstyle{remark}
\newtheorem{remark}[theorem]{Remark}
\theoremstyle{plain}

\usepackage[textsize=tiny]{todonotes}

\input{sections/macros}

\icmltitlerunning{Structural Limits of Parallel Search in Continuous Chain-of-Thought}

\begin{document}

\twocolumn[
  \icmltitle{Structural Limits of Parallel Search in Continuous Chain-of-Thought}

  \icmlsetsymbol{equal}{*}

  \begin{icmlauthorlist}
    \icmlauthor{Dinh Minh Hai}{vinuni}
    \icmlauthor{Pham Tien Kha}{vinuni}
  \end{icmlauthorlist}

  \icmlaffiliation{vinuni}{Center for AI Research, VinUniversity, Hanoi, Vietnam}

  \icmlcorrespondingauthor{Dinh Minh Hai}{hai.dm2@vinuni.edu.vn}

  \icmlkeywords{Latent Reasoning, Continuous Chain-of-Thought, Superposition, Transformers}

  \vskip 0.3in
]

\printAffiliationsAndNotice{}  

\input{sections/00_abstract.tex}
\input{sections/01_intro.tex}
\input{sections/02_method.tex}
\input{sections/03_exp.tex}
\input{sections/04_conclusion.tex}

\section*{Impact Statement}

This paper presents theoretical and diagnostic work aimed at advancing the
understanding of latent reasoning in Transformers. For practitioners and
researchers, its primary consequence is methodological: continuous
chain-of-thought should not be assumed to execute parallel search, and claims
of parallel latent reasoning should be evaluated on shortcut-free tasks with
random labelings and causal frontier probes.

\bibliography{sections/references}
\bibliographystyle{icml2026}

\newpage
\appendix
\onecolumn
\input{sections/05_appdix.tex}

\end{document}

%% file: sections/macros.tex
\providecommand{\figpending}[2]{%
  \IfFileExists{#1}{\includegraphics[width=\linewidth]{#1}}{%
    \fbox{\parbox{0.95\linewidth}{\centering\vspace{1.2em}\textcolor{red}{[pending figure: #2]}\vspace{1.2em}}}}}

\providecommand{\Voc}{\mathrm{Voc}}
\providecommand{\R}{\mathbb{R}}
\providecommand{\E}{\mathbb{E}}
\providecommand{\Prob}{\mathbb{P}}
\providecommand{\one}{\mathbf{1}}
\providecommand{\Mt}{\tilde{M}}
\providecommand{\Mdc}{\tilde{M}_{\mathrm{dc}}}
\providecommand{\reff}{r_{\mathrm{eff}}}
\providecommand{\keff}{k_{\mathrm{eff}}}
\providecommand{\knet}{k_{\mathrm{net}}}
\providecommand{\VSR}{\mathrm{VSR}}
\providecommand{\CVD}{\mathrm{CV}^2_{\Delta}}
\providecommand{\Dbar}{\bar{\Delta}}

\providecommand{\smem}{\sigma_{\mathrm{mem}}}
\providecommand{\Ccond}{C_{\mathrm{cond}}}
\providecommand{\acond}{a^{\mathrm{cond}}}
\providecommand{\Lfront}{\mathcal{L}_{\mathrm{front}}}
\providecommand{\LCE}{\mathcal{L}_{\mathrm{CE}}}
\providecommand{\Sph}{\mathbb{S}^{d-1}}
\providecommand{\Unif}{\mathrm{Unif}}
\providecommand{\iid}{\overset{\mathrm{i.i.d.}}{\sim}}
\providecommand{\convp}{\xrightarrow{\;p\;}}
\providecommand{\rank}{\operatorname{rank}}
\providecommand{\tr}{\operatorname{tr}}
\providecommand{\Var}{\operatorname{Var}}
\providecommand{\KL}{\operatorname{KL}}
\providecommand{\Hact}{H_{\mathrm{active}}}

%% file: sections/00_abstract.tex
\begin{abstract}
We introduce a unified theory of single-vector continuous-thought recurrence in
Transformers to resolve an apparent contradiction in the 2025--2026
latent-reasoning literature. Constructive analyses prove that continuous
thoughts can execute parallel breadth-first search by superposition and learn it
under gradient flow, whereas empirical audits report single-threaded collapse,
mixture washout, or width-limited search restricted to models trained from
scratch. We show that these findings occupy distinct boundary regimes of one
structural mechanism governed by two walls: a geometric capacity ceiling of
order $d/\ln n$ with absorbing false positives, and three coupled laws of the
column-centered bilinear attention operator $\Mt = \Pi U^{\top} K^{\top} Q U$.
Law~I proves an exact shift-invariant coverage--interference conservation law
unifying head-dimension and representation-anisotropy bottlenecks, showing that
$H$ heads ($Hh = d$) cannot remove interference whenever $|\Voc| > d + H$.
Law~II proves $\keff/k \convp e^{-c^2}$ directly on uniform spherical codes
without Gaussian surrogates and closes the Softmax filtering window under
bounded kurtosis, while Law~III proves that once $|\Voc| > h + 1$, answer-level
supervision drives $\beta(t) \to \infty$ and $\keff(t) \to 1$ even below the
static window, full-frontier supervision stalls at a finite Pareto equilibrium,
and bypassing condensation via depth requires $L = \Omega(k)$ serial peeling
layers. Existing measurements on shortcut-free graphs, permuted-label ProsQA,
and pretrained Pythia and Qwen2.5 models ($\reff \in [15, 24]$) align with all
three laws, closing single-vector parallel search at $|\Voc| > d$, establishing
causal evaluation criteria, and isolating single-path compression and
multi-vector memory as the regimes that remain open.
\end{abstract}

%% file: sections/01_intro.tex
\section{Introduction}
\label{sec:intro}

Recent studies of continuous chain-of-thought reasoning appear to contradict
one another on a basic question: can a Transformer search multiple reasoning
paths in parallel inside a single fed-back hidden state?
\citet{zhu2025reasoning} construct a two-layer Transformer that solves graph
reachability in $D$ continuous steps by superposing every reachable vertex in
one vector, and \citet{zhu2026emergence} prove that gradient flow learns this
solution from scratch. By contrast, empirical audits of pretrained models find
that Soft Thinking collapses onto one dominant branch~\citep{wu2026single}, that
continuous mixtures dilute as scale grows~\citep{backour2026dynamics}, and that
continuous CoT trails discrete CoT on realistic traces~\citep{yerram2026training}.
\citet{rizvimartel2026illusion} attribute collapse in pretrained models to
next-token pretraining and report that models trained from scratch do learn
width-limited superposition, while \citet{gozeten2025continuous} propose
full-frontier supervision (CoT2) to incentivize parallel exploration.

\begin{figure*}[t]
  \centering
  \includegraphics[width=\textwidth]{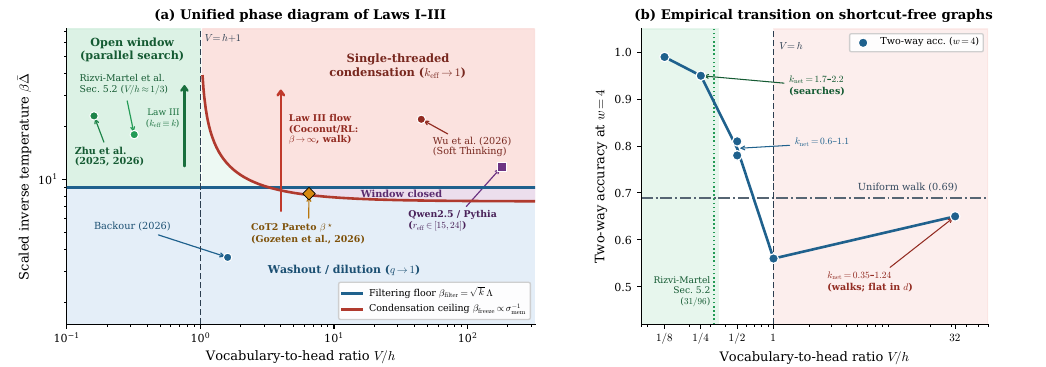}
  \caption{\textbf{Unified phase diagram of single-vector parallel search and
    empirical verification.} \textbf{(a)} Laws I--III divide the
    $(V/h, \beta\Dbar)$ plane into four regimes. For $V \le h + 1$, the
    condensation ceiling diverges and parallel search is both representable and
    preserved by gradient flow~\citep{zhu2025reasoning,zhu2026emergence}; the
    from-scratch ProsQA sweep of~\citet{rizvimartel2026illusion} (Section~5.2,
    $V/h \approx 31/96$) lies in this small-vocabulary zone. For $V > h + 1$,
    Law~I forces nonzero interference, creating a finite condensation ceiling
    $\beta_{\mathrm{freeze}}$ that collides with the filtering floor
    $\beta_{\mathrm{filter}}$; \citet{wu2026single}
    and~\citet{backour2026dynamics} observe the two opposing edges of this
    closing window. Under Law~III, answer-level supervision (Coconut/RL, red
    arrow) drives $\beta \to \infty$ directly into single-path collapse even
    when a static wedge remains, whereas full-frontier supervision (CoT2, amber
    diamond) stalls at a finite Pareto equilibrium $\beta^{\star}$. Pretrained
    Qwen2.5 and Pythia feedback states ($\reff \in [15, 24]$) sit deep inside
    the closed-window region. \textbf{(b)} Existing shortcut-free graph
    measurements (\Cref{tab:vh}) confirm the $V/h$ transition directly: clear
    search ($\knet = 1.7$--$2.2$) appears only for $V/h \le 1/4$, degrades at
    $V/h = 1/2$, and collapses to a uniform random walk at $V/h \ge 1$.}
  \label{fig:phase}
\end{figure*}

These results do not contradict one another, because each study probes a
different boundary regime of one mathematical structure. \Cref{fig:phase}
places all six lines of work on a single phase diagram indexed by the
vocabulary-to-head ratio $V/h$ and the scaled Softmax inverse temperature
$\beta\Dbar$. Whenever the vocabulary fits inside a head ($V \le h + 1$),
embeddings can be arranged without cross-talk, so parallel superposition is both
representable and stable under gradient flow; this is the regime
of~\citet{zhu2025reasoning,zhu2026emergence} and of the small-vocabulary
from-scratch sweep of~\citet{rizvimartel2026illusion}. Once $V > d$ (or
$V > h + 1$ for a single full-vocabulary head), low-rank bilinear attention
enforces an unavoidable interference floor that closes the Softmax filtering
window and turns answer-level optimization into winner-take-all collapse.

The first key object of our theory is the column-centered bilinear matching
operator $\Mt = \Pi U^{\top} K^{\top} Q U \in \R^{V \times V}$, where
$U \in \R^{d \times V}$ holds token embeddings, $Q, K \in \R^{h \times d}$ are
learned head projections, and $\Pi = I_V - \frac{1}{V}\one\one^{\top}$ removes
Softmax's exact columnwise shift symmetry. Its spectral effective rank
$\reff(\Mt) = (\tr \Mt)^2 / \|\Mt\|_F^2$ is bounded above by
$\min(h, \rank(U), V - 1)$ and governs three coupled laws that sit beneath the
classical capacity ceiling $k^{\star} = \Theta(d/\ln n)$ (Wall~1). Law~I
establishes an exact conservation identity between off-diagonal variance
$\VSR(M)$ and diagonal heterogeneity $\CVD(M)$, showing that no choice of
learned projections $(U, Q, K)$ or multi-head partitioning across $H$ heads
($Hh = d$) can eliminate interference once $V > d + H$, and reducing to an exact
anisotropy identity in terms of $\reff(\Sigma)$ and the mean cone $\bar{u}$ when
$Q = K = I_d$. Law~II closes the Gaussian-surrogate gap for spherical codes by
proving $\keff/k \convp e^{-c^2}$ directly on $\Sph$ with no relative rate
condition on $k/d$, and combines Law~I with bounded kurtosis to show that the
feasible Softmax temperature window closes at
$k \lesssim \reff(\Mt) / \bigl(\Lambda^2 (1 - \reff(\Mt)/(V - 1))\bigr)$.
Law~III proves that under gradient flow on one-step expansion, answer-level
supervision drives $\beta(t) \to \infty$ and $\keff(t) \to 1$ whenever
$V > h + 1$, even below the static window $h/\Lambda^2$, whereas full-frontier
supervision equilibrates at a finite Pareto point $\beta^{\star}$ with positive
leakage and reduced breadth; stacking $L$ layers between thoughts bypasses
single-layer condensation only through serial peeling of depth $L = \Omega(k)$.

Relative to prior audits and theory, this framework closes the remaining
from-scratch escape hatch and replaces symptom-level descriptions with a causal,
quantitative mechanism. Whereas~\citet{rizvimartel2026illusion} treat
from-scratch training as a counterexample to collapse and rely on Logit-Lens
probes, our measurements on shortcut-free graphs with $V = 1{,}024$ and
$h = 32$ show flat accuracy across $d \in [64, 768]$ and causal expansion of
only $\knet \approx 1$ source, while reproducing their width-scaling on
ordered-label ProsQA and eliminating it by permuting labels. Compared
to~\citet{gu2026many} and~\citet{gozeten2025continuous}, who establish
$d/\log n$ capacity orders and packing bounds, Laws I--III identify the tighter
bilinear head bottleneck and the dynamical instability that prevent trained
models from using even the static beam budget, with the exact boundaries and
empirical limitations collected in \Cref{sec:implications}.

%% file: sections/02_method.tex
\section{Setup and notation}
\label{sec:setup}

Following~\citet{zhu2025reasoning}, a prompt lists the edges of a directed graph
$G = (V_G, E_G)$, two candidate vertices $c_1, c_2$, and a root $r$ from which
exactly one candidate is reachable. A Transformer emits $C$ continuous thoughts
$[t_1], \dots, [t_C]$, each equal to the final-layer hidden state fed back as
the next input, and then outputs the reachable candidate. We denote by $V_c$ the
vertices reachable from $r$ within $c$ steps, by $F_c = V_c \setminus V_{c-1}$
the step-$c$ frontier, and by $N^{+}(S)$ the out-neighbors of a vertex set $S$.

To avoid notation collisions across capacity, attention, and depth analyses, we
fix one symbol for each quantity throughout the text and figures. Model residual
width is $d$, head count is $H$, per-head dimension is $h = d/H$, and depth
between consecutive continuous thoughts is $L$. Vocabulary size is
$V = |\Voc|$, token embeddings form $U = [u_1, \dots, u_V] \in \R^{d \times V}$,
head projections are $Q, K \in \R^{h \times d}$, and
$M = U^{\top} K^{\top} Q U \in \R^{V \times V}$ is the bilinear matching
operator with column-centered form $\Mt = \Pi M$ and doubly centered form
$\Mdc = \Pi M \Pi$, where $\Pi = I_V - \frac{1}{V}\one\one^{\top}$. The spectral
effective rank of any matrix $A$ with $\tr A \neq 0$ is
$\reff(A) = (\tr A)^2 / \|A\|_F^2$. In a given prompt, $C \subseteq \Voc$
($|C| = n$) is the candidate set, $S \subseteq C$ ($|S| = k$) is the active
frontier, $w$ is the layer width of our graph generator, and
$\Lambda = \ln\frac{n - k}{\varepsilon k}$ is the Softmax filtering log-margin.
Given logits $s_w$ ($w \in C$) and inverse temperature $\beta > 0$, the Softmax
weights are $a_w(\beta) \propto e^{\beta s_w}$, the off-frontier leakage mass is
$q = \sum_{w \in C \setminus S} a_w$, the conditional weights on $S$ are
$\acond_v = a_v / (1 - q)$, and the effective frontier breadth is the inverse
participation ratio $\keff = \bigl(\sum_{v \in S} (\acond_v)^2\bigr)^{-1}$.

\begin{remark}[Width required by exact orthonormality]
\label{rem:width}
The construction of~\citet{zhu2025reasoning} assumes orthonormal content
embeddings ($U^{\top} U = I_V$) and width $d = 3 d_{\mathrm{TE}} + d_{\mathrm{PE}}$
with $d_{\mathrm{TE}} \ge V$, forcing $d \ge 3V + d_{\mathrm{PE}}$. For
Llama-3-8B ($V = 128{,}256$, $d = 4{,}096$), this requirement exceeds actual
width by a factor of 94. Realistic Transformers therefore operate deep in the
non-orthogonal regime $V \gg d \gg h$.
\end{remark}

\section{The capacity ceiling and the three laws}
\label{sec:theory}

We organize the theory around the sequence of escape hatches available to a
continuous-thought Transformer when exact orthonormality fails. Each subsection
states the formal obstruction at the exact strength proved; complete proofs of
Laws I--III appear in \Cref{app:proofs}.

\subsection{The capacity ceiling of a single continuous thought}
\label{sec:wall1}

Even before considering attention heads or optimization, a single
$d$-dimensional vector imposes a sharp representational ceiling on
non-orthogonal superposition. For a thought $t \in \R^d$ and a subset
$S \subseteq C$, the threshold readout
$R_{\tau}(t) = \{v \in C : \langle t, u_v \rangle > \tau\}$ faithfully
represents $S$ when its margin
$\gamma(t, S) = \min_{v \in S} \langle t, u_v \rangle - \max_{w \in C \setminus S} \langle t, u_w \rangle$
is positive. Analyzing the idealized recursion $\hat{S}_c = R_{\tau_c}(t_c)$,
$t_{c+1} = \mathrm{normalize}\bigl(\sum_{v \in \hat{S}_c \cup N^{+}(\hat{S}_c)} u_v\bigr)$
isolates representational capacity from all architectural and training effects.

\begin{lemma}[Single-step capacity]
\label{lem:capacity}
Let $t_S = k^{-1/2} \sum_{v \in S} u_v$ with $|S| = k$.
\begin{enumerate}[label=\arabic*.,leftmargin=*]
  \item \textup{Worst case:} For arbitrary unit codes of mutual coherence
    $\mu = \max_{v \neq w} |\langle u_v, u_w \rangle|$, $(2k - 1)\mu < 1$
    suffices; by the Welch bound~\citep{welch1974lower}, worst-case guarantees
    stop near $\sqrt{d}/2$.
  \item \textup{Random spherical codes ($u_v \iid \Unif(\Sph)$):} If
    $k \le d / (8 \ln(n/\delta))$, then $R_{\tau}(t_S) = S$ with probability at
    least $1 - \delta$ at $\tau = 1/(2\sqrt{k})$. Conversely, as $d \to \infty$
    with $\ln n = o(d)$ and $k = o(n)$, if $k \ge (1 + \varepsilon) d / (2 \ln n)$
    for fixed $\varepsilon \in (0, 1]$, then $\Prob(\gamma(t_S, S) < 0) \to 1$.
\end{enumerate}
\end{lemma}

\begin{theorem}[Sharp threshold and absorbing false positives]
\label{thm:threshold}
Under random spherical codes and idealized superposition BFS:
\begin{enumerate}[label=\arabic*.,leftmargin=*]
  \item If $K = |V_C| \le d / (8 \ln(n(C + 1)/\delta))$, oracle thresholds
    recover $\hat{S}_c = V_c$ for every $c \le C$ with probability at least
    $1 - \delta$.
  \item In the regime of \Cref{lem:capacity}(2), if
    $|V_c| \ge (1 + \varepsilon) d / (2 \ln n)$ for some $c \le C$, then with
    probability tending to $1$ no sequence of thresholds recovers $V_{c'}$ for
    all $c' \le c$.
  \item \textup{Absorbing errors:} Any false positive $w \notin V_c$ admitted at
    step $c$ persists and spreads to all descendants $N^{\le c' - c}(w)$ at steps
    $c' > c$, whereas dropped reachable vertices can return from surviving
    in-neighbors at step $c + 1$.
\end{enumerate}
\end{theorem}

\begin{corollary}[Depth limit of a continuous thought]
\label{cor:depth}
If $b^c \le |V_c| \le A b^c$ ($b \ge 2$), faithful superposition BFS fails with
probability tending to $1$ no later than
$c \ge \log_b\bigl((1 + \varepsilon) d / (2 \ln n)\bigr)$.
\end{corollary}

In simulation over $d \in \{64, \dots, 4096\}$ and
$n \in \{10^2, 10^3, 10^4\}$, all 18 single-step transitions fall within
$1.01$ to $1.18$ times the finite-size prediction of \Cref{lem:capacity}, and
$98.4\%$ of intermediate false positives persist to the final step while
$94.7\%$ of false negatives recover. Wall~1 already restricts idealized
superposition to a beam of width $O(d/\ln n)$; we now ask why trained
Transformers fall far below even this beam.

\subsection{Coverage, interference, and multi-head partitioning}
\label{sec:law1}

A natural hope is that learned attention projections $Q, K \in \R^{h \times d}$
or multiple heads $H = d/h$ can arrange token embeddings to avoid the
random-code interference assumed in Wall~1. Because Softmax over keys
$w \in [V]$ is strictly invariant under columnwise shifts
$M \mapsto M + \one c^{\top}$, any true obstruction must also be
shift-invariant; raw off-diagonal energy is not, as shown by the regular simplex
$M = I_V - \frac{1}{V}\one\one^{\top}$ at $V = h + 1$, which has nonzero
off-diagonal entries yet zero Softmax interference.

Passing to $\Mt = \Pi M$ removes this gauge symmetry. For each $v \in [V]$,
define the off-diagonal column mean
$\bar{M}_{\mathrm{off},v} = \frac{1}{V - 1}\sum_{w \neq v} M_{wv}$, the shift-invariant
self-match gap $\Delta_v = M_{vv} - \bar{M}_{\mathrm{off},v}$ (mean
$\Dbar = \frac{1}{V}\sum_v \Delta_v > 0$), and the off-diagonal column variance
$\sigma^2_{\mathrm{off},v} = \frac{1}{V - 1}\sum_{w \neq v}(M_{wv} - \bar{M}_{\mathrm{off},v})^2$ (mean
$\bar{\sigma}^2_{\mathrm{off}}$). Define the gap heterogeneity
$\CVD(M) = \frac{1}{V}\sum_v (\Delta_v - \Dbar)^2 / \Dbar^2$ and the
Variance-to-Signal Ratio $\VSR(M) = \bar{\sigma}^2_{\mathrm{off}} / \Dbar^2$.

\begin{theorem}[Law I: Shift-invariant coverage--interference conservation law]
\label{thm:law1}
Let $V \ge 2$, $U \in \R^{d \times V}$, $Q, K \in \R^{h \times d}$,
$M = U^{\top} K^{\top} Q U$, and $\Mt = \Pi M$, with $\Dbar > 0$. Then:
\begin{enumerate}[label=\textup{(\alph*)},leftmargin=*]
  \item \textup{Shift invariance and rank bound.} $\Mt$, $\Delta_v$, $\Dbar$,
    $\CVD(M)$, $\VSR(M)$, and $\reff(\Mt)$ are exactly invariant under
    $M \mapsto M + \one c^{\top}$ for all $c \in \R^V$, and
    $\rank(\Mt) \le \min(h, \rank(U), V - 1)$.
  \item \textup{Exact conservation law and rank floor.}
    $\tr(\Mt) = (V - 1)\Dbar > 0$, $\reff(\Mt) \le \rank(\Mt)$, and
    \begin{equation}
      \label{eq:law1}
      \begin{aligned}
        &V\,\VSR(M) + \CVD(M) = \frac{V - 1}{\reff(\Mt)} - 1 \\
        &\qquad \ge \frac{V - 1}{\min(h, \rank(U), V - 1)} - 1.
      \end{aligned}
    \end{equation}
  \item \textup{Equality characterization.} Equality in the rank lower bound
    holds iff $\Mt = \alpha P$ ($\alpha > 0$) for an orthogonal projection $P$ of
    rank $r_{\max} = \min(h, \rank(U), V - 1)$ satisfying $P\one = 0$ (a
    centered Parseval tight frame, forcing $\Mt$ to be symmetric positive
    semidefinite). Under equality, $\CVD(M) = 0$ iff $P_{vv} = r_{\max}/V$ for
    all $v$.
  \item \textup{No escape via uneven coverage.} For every
    $k \in \{2, \dots, V\}$,
    \begin{equation}
      \label{eq:law1d}
      \frac{1}{k}\CVD(M) + \frac{k - 1}{k}\VSR(M) \;\ge\;
      \frac{k - 1}{kV}\biggl(\frac{V - 1}{\reff(\Mt)} - 1\biggr),
    \end{equation}
    with strict inequality whenever $\CVD(M) > 0$ (and with the
    finite-population factor $\frac{V - k}{V - 2}$ under without-replacement
    sampling).
  \item \textup{Anisotropy and mean cone.} When $Q = K = I_d$, with
    $\bar{u} = \frac{1}{V} U\one$ and
    $\Sigma = \frac{1}{V}(U\Pi)(U\Pi)^{\top}$ ($\tr\Sigma > 0$),
    \begin{equation}
      \label{eq:law1e}
      \frac{1}{\reff(\Mt)} \;=\; \frac{1}{\reff(\Sigma)}
        + \frac{\bar{u}^{\top}\Sigma\bar{u}}{(\tr\Sigma)^2}
      \;\ge\; \frac{1}{\reff(\Sigma)},
    \end{equation}
    with equality iff $\Sigma\bar{u} = 0$.
\end{enumerate}
\end{theorem}

\Cref{thm:law1} closes the single-head optimization escape hatch for every
$V > h + 1$: a head can lower cross-talk $\VSR(M)$ only by raising gap
heterogeneity $\CVD(M)$ (dropping coverage of parts of the vocabulary), and
Part~(d) shows that trading cross-talk for uneven coverage strictly increases
total member-logit dispersion. Part~(e) places pretrained anisotropy on the
exact same footing, showing that a narrow representation cone lowers
$\reff(\Mt)$ even if $h = d$. Splitting the vocabulary across $H$ heads
($Hh = d$) shifts the threshold from $h + 1$ to $d + H$, which still leaves
every realistic LLM above the floor.

\begin{corollary}[Multi-head partitioning barrier]
\label{cor:multihead}
Consider $H$ attention heads $M^{(1)}, \dots, M^{(H)}$ of head dimension $h$
($Hh = d$) covering $[V]$ via subsets $V_1, \dots, V_H$
($\bigcup_j V_j = [V]$, $V > H$). Then some head $j^{*}$ covers
$|V_{j^{*}}| \ge \lceil V/H \rceil \ge 2$ tokens and obeys
\begin{equation}
  \label{eq:multihead}
  |V_{j^*}|\,\VSR\Bigl(M^{(j^*)}|_{V_{j^*}}\Bigr)
  + \CVD\Bigl(M^{(j^*)}|_{V_{j^*}}\Bigr) \;\ge\; \frac{V - H}{d} - 1.
\end{equation}
Eliminating the interference floor across all $H$ heads requires
$V \le d + H$, or $V \le d$ if each head reserves one dimension for an attention
sink ($h \ge 2$).
\end{corollary}

\begin{figure*}[t]
  \centering
  \includegraphics[width=\textwidth]{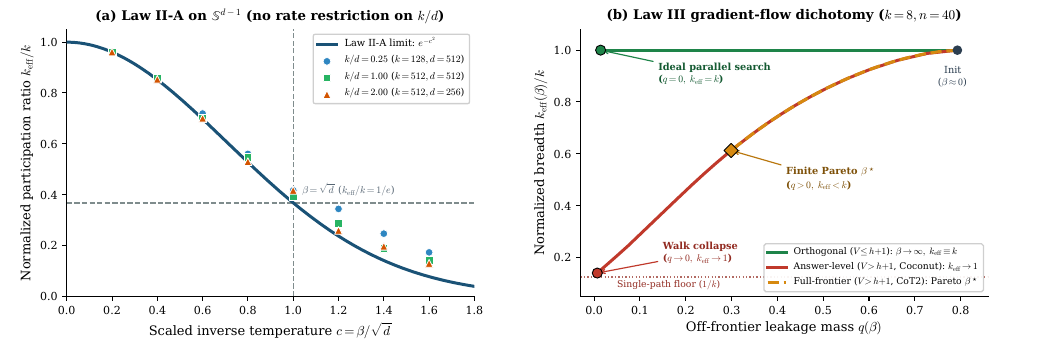}
  \caption{\textbf{Direct spherical condensation (Law II-A) and the
    gradient-flow dichotomy (Law III).} \textbf{(a)} Inverse participation ratio
    $\keff/k$ on uniform spherical codes $u_1, \dots, u_k \sim \Unif(\Sph)$ at
    $\beta = c\sqrt{d}$. Empirical averages match the exact limit $e^{-c^2}$
    across $k/d \in \{0.25, 1.0, 2.0\}$, confirming that \Cref{thm:law2a}
    requires no relative rate restriction between $k$ and $d$. \textbf{(b)}
    Exact 1-step gradient-flow trajectories in the leakage--breadth plane
    $(q(\beta), \keff(\beta)/k)$ for $k = 8$, $n = 40$. In the orthogonal regime
    ($V \le h + 1$, green), $\beta \to \infty$ reaches ideal parallel search
    ($q = 0$, $\keff = k$). Once $V > h + 1$, answer-level supervision (Coconut,
    red) drives $\beta \to \infty$ straight to single-path walk collapse
    ($q \to 0$, $\keff \to 1$), whereas full-frontier supervision (CoT2, amber
    dashed) halts at the interior Pareto equilibrium $\beta^{\star}$ with both
    positive leakage and reduced breadth.}
  \label{fig:laws}
\end{figure*}

\subsection{Softmax condensation and the closing phase window}
\label{sec:law2}

Even when interference is unavoidable, a model might try to tune its Softmax
inverse temperature $\beta$ to sit between two hazards: low $\beta$ leaks
attention mass onto the $n - k$ non-members, while high $\beta$ amplifies
member-score fluctuations into single-node condensation. We first prove the
exact condensation law directly on uniform spherical codes $\Sph$, removing the
Gaussian-surrogate assumption of earlier analyses, and then derive the closing
phase window for arbitrary deterministic heads $(U, Q, K)$.

\begin{theorem}[Law II-A: Direct spherical participation ratio]
\label{thm:law2a}
Let $u_1, \dots, u_k \iid \Unif(\Sph)$, $\Sigma_S = \sum_{v=1}^{k} u_v$,
$t_S = \Sigma_S / \|\Sigma_S\|_2$, and $\ell_v = \langle t_S, u_v \rangle$. Fix
any $c > 0$ and set $\beta = c\sqrt{d}$. Then, as $k \to \infty$ and
$d \to \infty$ jointly (with no relative rate restriction between $k$ and $d$),
\begin{equation}
  \label{eq:law2a}
  \frac{\keff}{k} \;\convp\; e^{-c^2}.
\end{equation}
\end{theorem}

\Cref{fig:laws}(a) verifies \Cref{thm:law2a} across
$k/d \in \{0.25, 1.0, 2.0\}$. To extend this condensation law to an arbitrary
deterministic learned head $(U, Q, K)$, consider its doubly centered matching
operator $\Mdc = \Pi M \Pi$ with $\Dbar > 0$ (which obeys
$\reff(\Mt) \le \reff(\Mdc) \le \min(h, \rank(U), V - 1)$). Under fresh random
labelings $C \subset [V]$ ($|C| = n$) and $S \subset C$ ($|S| = k$), let
$s_w = \frac{1}{\sqrt{k}\,\Dbar}\sum_{v \in S}(\Mdc)_{wv}$, let
$\hat{\sigma}_S^2$ and $\hat{\mu}_4(S)$ be the empirical within-$S$ variance and
fourth central moment, and let $\smem^2 = \E_S[\hat{\sigma}_S^2]$.

\begin{theorem}[Law II-B: Bilinear head condensation phase window]
\label{thm:law2b}
Fix any deterministic $(U, Q, K)$ with $\Mdc = \Pi M \Pi$, $\Dbar > 0$,
$V \ge 5$, and $3 \le k \le (V + 1)/2$. Let
$\Lambda = \ln\frac{n - k}{\varepsilon k}$ and
$\Lambda' = \Lambda + \ln(1 - \varepsilon)$, and assume the bounded-kurtosis
condition $\E_S[\hat{\mu}_4(S)] \le K\smem^4$ ($K \ge 1$). Suppose that at
$\beta > 0$,
\[
  \Prob_{C,S}\bigl(q \le \varepsilon \text{ and } \keff \ge \theta k\bigr)
  \;\ge\; 1 - \delta
\]
with $\delta < \frac{1}{8K}$, under either (i)
$\theta = \theta_K := 1 - \frac{1}{2048 K^2}$ with $\Ccond = \Ccond(K)$, or
(ii) $\theta = 1/e$ with upper-tail quantile separation
$q_{1-\alpha}(s_S) - q_{1 - 1/(4e)}(s_S) \ge c_0\smem$ holding with probability
$p_0 > \delta$. Then with $C_2 = (10 + 2\theta^{-1/2})\Ccond$ and
$c_{k,V} = \frac{(k-2)(V-k)(V-1)}{k(V-2)(V-3)} \in [\frac{1}{6}, 1]$:
\begin{enumerate}[label=\textup{(\alph*)},leftmargin=*]
  \item \textup{Filtering lower bound:}
    $\beta\Dbar \ge \sqrt{k}\,(\Lambda' - C_2)_{+}$.
  \item \textup{Condensation upper bound:} $\beta\Dbar \le \Ccond/\smem$, where
    \[
      \smem^2 \;\ge\; c_{k,V}\,\frac{k - 1}{kV}
        \biggl(\frac{V - 1}{\reff(\Mdc)} - 1\biggr).
    \]
  \item \textup{Closing phase window:} Whenever $\Lambda' > C_2$,
    \begin{equation}
      \label{eq:window}
      \begin{aligned}
        k &\le \frac{\Ccond^2}{c_{k,V}\,\frac{k-1}{k}\,\frac{V-1}{V}\,(\Lambda' - C_2)^2} \\
        &\qquad \cdot \frac{\reff(\Mdc)}{1 - \reff(\Mdc)/(V - 1)} \\
        &\lesssim \frac{\reff(\Mdc)}{\Lambda^2\bigl(1 - \reff(\Mdc)/(V - 1)\bigr)}.
      \end{aligned}
    \end{equation}
\end{enumerate}
\end{theorem}

\begin{remark}[Necessity of bounded kurtosis: cross-polytope and Rankin bound]
\label{rem:kurtosis}
The bounded-kurtosis condition in \Cref{thm:law2b} is tight. At $V = 2h$, the
cross-polytope $U = [I_h, -I_h]$ has $\smem^2 \asymp 1/(2h)$, yet a random $S$
of size $k \ll \sqrt{h}$ contains no antipodal pair with probability
$1 - O(k^2/h)$, giving $\hat{\sigma}_S = 0$ and $\keff = k$ because its
interference is localized on $2h$ entries
($\E[\hat{\mu}_4]/\smem^4 = \Theta(h)$). By Rankin's
bound~\citep{rankin1955closest}, no configuration with $V > 2h$ can keep all
pairwise inner products non-positive, and delocalized high-dimensional
dictionaries obey bounded kurtosis with $K = O(1)$.
\end{remark}

\Cref{thm:law2b} unifies two opposing empirical failure modes: violating the
upper bound produces the single-threaded collapse of~\citet{wu2026single},
whereas violating the lower bound produces the uniform dilution
of~\citet{backour2026dynamics}.

\subsection{Gradient-flow dynamics and the depth trade-off}
\label{sec:law3}

A third escape hatch remains: what if a Transformer uses a wide head (such as
$h = 256$, where $h/\Lambda^2 \approx 12$), changes the training loss to
outcome-only RL or full-frontier supervision (CoT2), or stacks $L$ layers
between consecutive thoughts? We show that gradient flow collapses parallel
search onto a walk even inside the static window once $V > h + 1$, and that
depth bypasses condensation only by converting parallel search into serial
peeling.

Consider the one-step expansion logits
$s_w = \frac{1}{\sqrt{k}}\sum_{v \in S} M_{wv}$ ($w \in C$) with sorted frontier
logits $s_{(1)} \ge \dots \ge s_{(k)}$, off-frontier maximum
$s^{\max}_{C \setminus S} = \max_{w \in C \setminus S} s_w$, and conditional gap
$g(\beta) = \E_{a(\cdot|S)}[s_v] - \E_{a(\cdot|C \setminus S)}[s_w]$.
\Cref{lem:bridge} connects standard output-logit cross-entropy directly to the
frontier mass $1 - q(\beta)$.

\begin{lemma}[Output-logit cross-entropy bridge]
\label{lem:bridge}
For a one-layer attention block $y(\beta) = \sum_{w \in C} a_w(\beta) v_w$ and
unembedding $W_U$ with cross-entropy loss $\LCE(\beta)$ on target $y^{\star}$,
if valid frontier edges map symmetrically to the answer margins
($\langle w_{y^{\star}} - w_{y'}, v_w \rangle = \alpha_{y'} > 0$ for $w \in S$
and $\gamma_{y'} \le 0$ for $w \in C \setminus S$), then
$\LCE(\beta) = \Phi(1 - q(\beta))$ for a $C^{\infty}$ strictly decreasing
function $\Phi$ ($\Phi' < 0$).
\end{lemma}

\begin{theorem}[Law III: Dynamical collapse dichotomy under gradient flow]
\label{thm:law3}
\leavevmode
\begin{enumerate}[label=\arabic*.,leftmargin=*]
  \item \textbf{Answer-level supervision}
    ($\mathcal{L}(\beta) = \Phi(1 - q(\beta))$, $\Phi' < 0$,
    $\dot{\beta} = -\mathcal{L}'(\beta)$): We have
    $\mathcal{L}'(\beta) = \Phi'(1 - q(\beta))\,q(\beta)(1 - q(\beta))\,g(\beta)$.
    Suppose $s_{(1)} > s^{\max}_{C \setminus S}$
    ($\Delta_{\max} = s_{(1)} - s^{\max}_{C \setminus S} > 0$). Then the
    forward-invariant basin $\mathcal{B} = (\beta_{\mathrm{crit}}, \infty)$ with
    $\beta_{\mathrm{crit}} = \inf\{\beta_0 : g(\beta) > 0 \ \forall \beta \ge \beta_0\} < \infty$
    is nonempty, and for every $\beta(0) \in \mathcal{B}$,
    $\beta(t) \to +\infty$ monotonically with
    $q(\beta(t)) \le (n - k) e^{-\beta(t)\Delta_{\max}} \to 0$. Consequently:
    \begin{itemize}[leftmargin=*]
      \item \textup{(}Orthogonal regime: $\VSR(M) = \CVD(M) = 0$, possible only
        for $V \le h + 1$\textup{)}: $\mathcal{B} = \R$ and
        $\keff(\beta(t)) \equiv k$ identically for all $t \ge 0$,
        recovering~\citet{zhu2026emergence}.
      \item \textup{(}Non-orthogonal regime: $V > h + 1$\textup{)}: Whenever
        $\arg\max_{v \in S} s_v$ is unique with gap
        $\delta_S = s_{(1)} - s_{(2)} > 0$,
        \[
          1 \;\le\; \keff(\beta(t)) \;\le\;
          \bigl(1 + (k - 1)e^{-\beta(t)\delta_S}\bigr)^2
          \;\xrightarrow{\,t \to \infty\,}\; 1,
        \]
        collapsing parallel search onto a single-path walk even when
        $k < h/\Lambda^2$.
    \end{itemize}
  \item \textbf{Full-frontier supervision}
    ($\Lfront(\beta) = -\frac{1}{k}\sum_{v \in S}\log a_v(\beta)$, CoT2):
    $\Lfront(\beta) = \log k - \log(1 - q(\beta))
      + \KL(\Unif(S) \,\|\, \acond(\beta))$ is strictly convex. In the
    orthogonal regime, $\beta(t) \to +\infty$ achieves $q \to 0$ and
    $\keff \equiv k$. Whenever $\Var_S(s_v) > 0$ and $\bar{s}_S > \bar{s}_C$,
    $\Lfront$ admits a unique finite global minimizer
    $\beta^{\star} \in (0, \infty)$ obeying the exact Pareto balance
    \begin{equation}
      \label{eq:pareto}
      \frac{q(\beta^{\star})}{1 - q(\beta^{\star})} \;=\;
      \frac{\E_{a(\cdot|S)}[s_v]\big|_{\beta^{\star}} - \bar{s}_S}
           {\bar{s}_S - \E_{a(\cdot|C \setminus S)}[s_w]\big|_{\beta^{\star}}}
      \;>\; 0,
    \end{equation}
    so full-frontier supervision cannot simultaneously drive $q \to 0$ and
    preserve $\keff \approx k$.
\end{enumerate}
\end{theorem}

\begin{corollary}[Weight decay]
\label{cor:wd}
For $\mathcal{L}_{\lambda}(\beta) = \Phi(1 - q(\beta)) + \frac{\lambda}{2}\beta^2$
($\lambda > 0$), $\beta(t)$ converges to a finite equilibrium
$\beta^{\star}(\lambda) \to \infty$ as $\lambda \to 0^{+}$. Whenever $\lambda$ is
small enough that $q(\beta^{\star}(\lambda)) \le \varepsilon < \frac{1}{k+1}$, we
have
$\beta^{\star}(\lambda) \ge \frac{1}{\Delta_{\max}}\log\frac{1-\varepsilon}{k\varepsilon}$
and
$\keff(\beta^{\star}(\lambda)) \le \bigl(1 + (k-1)(\frac{k\varepsilon}{1-\varepsilon})^{\delta_S/\Delta_{\max}}\bigr)^2$.
\end{corollary}

\Cref{fig:laws}(b) illustrates the three dynamical trajectories of
\Cref{thm:law3}. The remaining architectural lever is depth $L$ between
consecutive thoughts. \Cref{prop:depth} separates what depth cannot change from
what it can trade off.

\begin{proposition}[Depth-$L$ channel invariance and sequential peeling trade-off]
\label{prop:depth}
\leavevmode
\begin{enumerate}[label=\arabic*.,leftmargin=*]
  \item \textup{Depth-invariant channel ceiling:} For any encoder
    $E : \mathcal{S}_k \to B_2^d(1)$ and any $L$-layer Transformer $D_L$
    recovering every $S \in \mathcal{S}_k$ with noise-robustness radius
    $\epsilon > 0$, independently of $L \ge 1$,
    $d \ge k\ln(n/k) / \ln(1 + 1/\epsilon)$.
  \item \textup{Parallel versus sequential peeling:} Every head in every layer
    $\ell \in [L]$ obeys Law~I. An $L$-layer residual Transformer can bypass
    single-layer Softmax condensation via sequential Orthogonal Matching
    Pursuit (OMP) peeling, where each layer extracts one remaining member
    $w_{\ell} \in S$ and subtracts $u_{w_{\ell}}$ from the residual stream
    (achievable in $L = k$ layers under mutual coherence
    $\mu < \frac{1}{2k - 1}$). However, expanding $k$ states through
    single-source layers with $\Hact$ active heads per layer requires depth
    $L \ge \lceil k/\Hact \rceil = \Omega(k)$.
\end{enumerate}
\end{proposition}

\Cref{prop:depth} completes the theoretical map: bypassing single-layer
condensation through depth requires linear depth in $k$, which converts parallel
superposition back into serial search along the layers while leaving the
single-vector channel ceiling intact.

%% file: sections/03_exp.tex
\section{Reconciling the 2025--2026 empirical record}
\label{sec:empirical}

We now test Laws I--III against our existing controlled experiments and against
prior published audits, showing that every observed regime falls where the
phase diagram in \Cref{fig:phase} predicts.

\subsection{Shortcut-free graphs and the \texorpdfstring{$V/h$}{V/h} phase transition}
\label{sec:shortcut-free}

To separate parallel search from label shortcuts, we train two-layer rotary
GPT-NeoX decoders from scratch with the Coconut curriculum~\citep{hao2025training}
on layered graphs ($D = 4$ layers, frontier width $w$, out-degree 2--3) with
fresh random injections into $V = 1{,}024$ labels per example. Every graph
heuristic (degrees, ancestor counts, undirected distance, label index) scores
$0.47$--$0.53$.

At fixed head dimension $h = 32$ ($V/h = 32$), sweeping model width
$d \in \{64, 256, 512, 768\}$ increases the Wall~1 beam budget $d/(2\ln n)$
twelvefold, yet two-way accuracy stays flat: $0.83, 0.85, 0.85, 0.82$ at $w = 2$
and $0.62, 0.65, 0.67, 0.65$ at $w = 4$ (slope $+0.003$ per doubling of $d$,
95\% CI $[-0.001, 0.006]$). Thoughts 2 and 3 hold $1.9$--$2.9$ and $1.4$--$2.5$
frontier vertices, matching the mean out-degree $2.5$ of a single vertex, and the
top layer-3 vertex hits an answer parent at the rate of a uniform random walk
(largest gap $0.057$). Causal intervention localizes the failure to expansion:
replacing thought 4 with an ideal superposition yields accuracy $0.73$--$1.00$
matching $\Phi(\sqrt{\reff/(2w)})$ in $8/9$ learned seeds, whereas replacing
thought 3 gives no gain and injected sets of $k \in \{2, 4, 6\}$ vertices expand
only $\knet = 0.35$--$1.24$ sources. This matches Law~II-B
($h/\Lambda^2 \approx 1.6$ at $h = 32$, $\Lambda \approx 4.5$) and
\Cref{cor:multihead} ($V = 1{,}024 > d$).

Varying $V/h$ in single-head models reproduces the phase boundary of Law~I
directly (\Cref{tab:vh} and \Cref{fig:phase}(b)). Clear search (thoughts 2 and 3
holding well above out-degree $2.5$, with $\knet = 1.7$--$2.2$) appears only when
$V/h \le 1/4$, where the content and buffer blocks fit near-orthogonally inside
the head. At $V/h = 1/2$, accuracy degrades identically across $(64, 128)$ and
$(128, 256)$ with $\knet \approx 1.0$, and at $V/h \ge 1$ search disappears.

\begin{table}[t]
  \caption{Search against $V/h$ on the shortcut-free generator
    ($n = n_{\min}$, one head except row 1). Clear search appears only for
    $V/h \le 1/4$, matching Law~I.}
  \label{tab:vh}
  \centering
  \scriptsize
  \setlength{\tabcolsep}{3pt}
  \begin{tabular}{@{}lcccc@{}}
    \toprule
    $V/h$ & Model & Acc.\ ($w{=}4/6$) & Held (t2/t3) & $\knet$ \\
    \midrule
    \input{results/v21_search_rows.tex} 
    \bottomrule
  \end{tabular}
\end{table}

\begin{table}[t]
  \caption{Wider heads at $V = 1{,}024$ (one seed per model). At $d = 512$,
    $h = 256$, hit rate equals a uniform walk despite $h/\Lambda^2 \approx 12$,
    confirming Law~III.}
  \label{tab:heads}
  \centering
  \scriptsize
  \setlength{\tabcolsep}{4pt}
  \begin{tabular}{@{}ccccccc@{}}
    \toprule
    $d$ & Heads & $h$ & $w{=}2$ & $w{=}4$ & Hit / Walk ($w{=}4$) & Acc.\ (Hit / Miss) \\
    \midrule
    \input{results/v21_headdim_rows.tex} 
    \bottomrule
  \end{tabular}
\end{table}

\begin{table}[t]
  \caption{Prior 2025--2026 studies positioned as boundary regimes of
    Laws I--III.}
  \label{tab:prior}
  \centering
  \small
  \begin{tabularx}{\linewidth}{@{}p{0.29\linewidth}X@{}}
    \toprule
    Study & Boundary regime in Laws I--III \\
    \midrule
    \citet{zhu2025reasoning,zhu2026emergence} &
      Orthogonal boundary $V \le h + 1$ ($\VSR = 0$); Law~III Part~1(b) preserves
      $\keff \equiv k$. \\
    \citet{rizvimartel2026illusion} &
      Sec.~5.2 from-scratch uses $V/h \approx 31/96 \approx 1/3$ with ordered
      labels; Laws I and III show collapse at $V > d$ is architectural and
      dynamical. \\
    \citet{wu2026single} &
      Upper condensation edge $\beta > \beta_{\mathrm{freeze}}$ of Law~II
      (single-threaded collapse). \\
    \citet{backour2026dynamics} &
      Lower washout edge $\beta < \beta_{\mathrm{filter}}$ of Law~II (uniform
      dilution). \\
    \citet{gozeten2025continuous} &
      Law~III Part~2(b): full-frontier CE halts at finite Pareto equilibrium
      $\beta^{\star}$ for $V > h + 1$. \\
    \citet{gu2026many} &
      Wall~1 order $d/\log n$; we add sharp constant $1/2$, absorbing errors,
      and Wall~2. \\
    \citet{hao2025training}; \citet{shen2025codi} &
      ProsQA relies on label order; pretrained feedback states have
      $\reff \in [15, 24]$ (Law~I(e)). \\
    \bottomrule
  \end{tabularx}
\end{table}

\Cref{tab:heads} tests the Law~III prediction on wider heads at
$V = 1{,}024$. At $d = 512$, widening from $h = 32$ (16 heads) to $h = 256$
(2 heads, $V/h = 4$) raises accuracy by $+0.080$ (single seed), yet the hit
rate equals the uniform walk ($0.380$ against $0.380$ at $w = 4$) and
thoughts 2--3 still hold $1.9$--$2.5$ vertices. The gain arises from a cleaner
final read when the walk misses ($0.739$ against $0.611$), not from search.
Law~III Part~1(c) explains this outcome: despite $h/\Lambda^2 \approx 12$,
$V = 1{,}024 > h + 1$ breaks symmetry and answer-level supervision collapses
$\keff \to 1$. Similarly, full-frontier CoT2 targets~\citep{gozeten2025continuous}
change accuracy by at most $0.06$ on any cell, matching the finite Pareto
equilibrium $\beta^{\star}$ of Law~III Part~2(b).

\subsection{ProsQA, pretrained LLMs, and prior studies}
\label{sec:prosqa}

The same framework resolves the discrepancy between ProsQA and shortcut-free
graphs. ProsQA vertex labels follow a topological depth order (mean depth $1.0$
for token 2 against $2.9$ for token 20). Reproducing~\citet{zhu2025reasoning}
(2 layers, $d = 768$, 8 heads) on ordered labels reaches $0.949 \pm 0.006$
accuracy ($0.95$ two-way) and scales with width from $0.58$ ($d = 32$) to $0.97$
($d = 1{,}024$), yet even these models expand at most $\knet \le 1.05$ injected
sources. Retraining on the exact same graphs with fresh random labelings drops
Coconut to $0.52$--$0.54$ across two seeds ($0.49$--$0.50$ without thoughts).
This directly reconciles~\citet{rizvimartel2026illusion} (Section~5.2 of
arXiv:2604.06374): their from-scratch sweep trains 2-layer models starting at
$d = 768$, 8 heads ($h = 96$) on a 40-token ProsQA subset with 31 depth-ordered
vertex labels ($V/h \approx 31/96 \approx 1/3$), placing it inside the
near-orthogonal small-vocabulary zone of Law~I while retaining label-order cues.

In pretrained models, Law~I(e) links interference directly to $\reff(\Sigma)$
and the mean cone $\bar{u}$. Across Pythia (70M--12B;~\citealp{biderman2023pythia})
and Qwen2.5 (0.5B--14B) on WikiText-103, input-embedding $\reff$ scales with
width (log--log slopes $0.70$ and $0.65$), whereas the final-layer hidden states
fed back by Coconut remain flat at $\reff \in [66, 112]$ (Pythia) and
$\reff \in [15, 24]$ (Qwen2.5), giving budgets of 5--8 and 1--2 states at
$n = 10^3$. Direct 4-shot entity injection confirms these budgets
($k^{\star} = 1.9$--$3.3$ for input embeddings, $1.0$--$2.0$ for mapped hidden
states), whereas 64-chain sampled frontiers of Qwen2.5-7B-Instruct exceed 2
states within two reasoning steps on GSM8K (3), ProntoQA (5), MATH-500 (6), and
2WikiMultiHopQA (6). Likewise, CODI thoughts~\citep{shen2025codi} exhibit median
perplexity $1.07$--$1.88$ and $\reff \in [2.5, 17.6]$, matching narrow
single-path compression rather than multi-branch superposition.

Superposed code capacity of order $d/\ln n$ connects to hyperdimensional
computing~\citep{plate1995holographic,kanerva2009hyperdimensional,frady2018capacity,thomas2021theoretical},
sparse feature superposition~\citep{elhage2022toy}, associative
recall~\citep{nichani2025understanding,vural2026learning}, and Transformer
communication bounds~\citep{sanford2023representational,sanford2024transformers},
while Law~III connects to max-margin attention selection~\citep{tarzanagh2023max}
and joint attention--MLP dynamics~\citep{tian2024joma}. \Cref{tab:prior}
summarizes how every 2025--2026 latent-reasoning study fits into Laws I--III
without contradiction.

%% file: results/v21_search_rows.tex
32 & 1024 lab., $h{=}32$ & 0.62--0.67/0.55--0.58 & 1.9--2.9/1.4--2.5 & 0.35--1.24 \\
1/8 & 64 lab., $h{=}512$ & 0.99/0.94 & 3.98/3.70 & 1.7--2.2 \\
1/4 & 64 lab., $h{=}256$ & 0.95/0.85 & 3.9/3.2 & 1.8--2.2 \\
1/2 & 64 lab., $h{=}128$ & 0.78/0.64 & 2.89/2.11 & 0.6--1.0 \\
1/2 & 128 lab., $h{=}256$ & 0.81/0.62 & 3.0--3.2/2.1--2.2 & 1.0--1.1 \\
1 & 256 lab., $h{=}256$ & 0.56/0.45 & 3.20/1.48 & 1.0--1.4 \\
\midrule
--- & Uniform walk & 0.69/0.62 & 2.5 & --- \\

%% file: results/v21_headdim_rows.tex
512 & 16 & 32 & 0.88 & 0.69 & 0.401/0.380 & 0.840/0.611 \\
512 & 2 & 256 & 0.96 & 0.81 & 0.380/0.380 & 0.955/0.739 \\
128 & 2 & 64 & 0.94 & 0.77 & 0.395/0.380 & 0.927/0.668 \\
64 & 2 & 32 & 0.86 & 0.63 & 0.391/0.380 & 0.783/0.573 \\

%% file: sections/04_conclusion.tex
\section{Implications for latent reasoning and limits}
\label{sec:implications}

\paragraph{What the theory closes.}
Laws I--III establish an architectural and dynamical boundary for single-vector
continuous-thought recurrence executing wide parallel search in a single
attention pass when $|\Voc| > d$. Because the obstruction arises from the rank
of $M = U^{\top} K^{\top} Q U$ and the gradient flow of Softmax, it cannot be
removed by dropping next-token pretraining, widening $d$ while $V > d$, switching
from Coconut to outcome-only RL, or adopting full-frontier CoT2 supervision.

\paragraph{What the evidence requires of evaluation.}
Benchmarks whose labels carry topological or statistical information about the
answer (such as ProsQA) cannot distinguish parallel search from a single-path
walk paired with label heuristics, and indirect probes such as Logit-Lens
entropy or latent-token ablation cannot separate the two. Future claims of
parallel latent search should be tested on tasks with fresh random labelings
and verified by causal frontier expansion ($\knet > 1$).

\paragraph{What remains open.}
Three distinct regimes lie outside the scope of our impossibility boundary and
merit direct investigation: (i) single-trajectory latent compression ($k = 1$,
as in CODI), where no multi-branch interference occurs and continuous thoughts
can shorten discrete reasoning chains; (ii) multi-vector or external-memory
recurrence, which widens the recurrent channel beyond a single $d$-dimensional
state; and (iii) serial peeling across depth $L = \Omega(k)$
(\Cref{prop:depth}) or non-bilinear attention mechanisms that break the
rank-$h$ Gram constraint of Law~I.

\paragraph{Empirical limitations.}
Our existing from-scratch experiments use two-layer decoders trained with one
Coconut curriculum, single seeds for the wider-head contrasts in
\Cref{tab:heads}, and training-free injection probes on pretrained Pythia and
Qwen2.5 models rather than full Coconut fine-tuning. Although Laws I--III
predict that deeper networks ($L \in \{4, 8\}$) and full LLM fine-tuning will
remain constrained by \Cref{prop:depth} and Law~I(e), multi-seed wider-head
sweeps, depth sweeps, and full fine-tuning on shortcut-free graphs remain open
empirical tests that could refine or falsify these predictions.

\section*{AI Use Statement}

Large language models were used to assist with proof checking, numerical
verification scripts, figure generation, and prose editing during manuscript
preparation. The authors take full responsibility for all mathematical
statements, proofs, experimental claims, and text in this paper.

%% file: sections/05_appdix.tex
\section{Complete Proofs of Laws I, II, and III}
\label{app:proofs}

This appendix provides self-contained proofs of \Cref{thm:law1} (Law~I),
\Cref{cor:multihead} (Multi-head partitioning barrier), \Cref{prop:depth}
(Depth-$L$ channel invariance and sequential peeling), \Cref{thm:law2a}
(Law~II-A, direct spherical participation ratio), \Cref{thm:law2b} (Law~II-B,
bilinear head condensation phase window), \Cref{lem:bridge}, \Cref{thm:law3}
(Law~III, dynamical collapse dichotomy), and \Cref{cor:wd}.

\subsection{Proof of \texorpdfstring{\Cref{thm:law1}}{Theorem 3.4} (Law I) and \texorpdfstring{\Cref{cor:multihead}}{Corollary 3.5}}
\label{app:law1}

\begin{proof}[Proof of \Cref{thm:law1}]
\textbf{Part (a).} Let $M' = M + \one c^{\top}$ for arbitrary $c \in \R^V$.
Since $\Pi\one = 0$, $\Mt' = \Pi(M + \one c^{\top}) = \Pi M = \Mt$, so
$\reff(\Mt)$ is invariant. Entrywise, $M'_{wv} = M_{wv} + c_v$ gives
$\bar{M}'_{\mathrm{off},v} = \bar{M}_{\mathrm{off},v} + c_v$, leaving
$\Delta_v = M_{vv} - \bar{M}_{\mathrm{off},v}$ and $M_{wv} - \bar{M}_{\mathrm{off},v}$ ($w \neq v$)
unchanged; hence $\Dbar$, $\CVD(M)$, $\sigma^2_{\mathrm{off},v}$, and $\VSR(M)$ are invariant.
For the rank bound, $\Mt = \Pi U^{\top} K^{\top} Q U$ implies
$\rank(\Mt) \le \min(\rank(\Pi), \rank(Q), \rank(U)) \le \min(h, \rank(U), V - 1)$.

\medskip
\noindent\textbf{Part (b).} Let
$\bar{M}_v = \frac{1}{V}\sum_{w=1}^{V} M_{wv} = \frac{1}{V}M_{vv} + \frac{V-1}{V}\bar{M}_{\mathrm{off},v}$.
Then
\begin{equation}
  \label{eq:app-diag}
  \Mt_{vv} = M_{vv} - \bar{M}_v = \frac{V - 1}{V}\Delta_v, \qquad
  \bar{M}_{\mathrm{off},v} - \bar{M}_v = -\frac{1}{V}\Delta_v.
\end{equation}
Summing over $v \in [V]$ gives $\tr(\Mt) = (V - 1)\Dbar > 0$, so
$\|\Mt\|_F > 0$ and $\reff(\Mt) > 0$. For each $v$ and $w \neq v$, writing
$\Mt_{wv} = (M_{wv} - \bar{M}_{\mathrm{off},v}) - \frac{1}{V}\Delta_v$ and using
$\sum_{w \neq v}(M_{wv} - \bar{M}_{\mathrm{off},v}) = 0$,
\[
  \sum_{w=1}^{V}\Mt_{wv}^2 = \frac{(V-1)^2}{V^2}\Delta_v^2 + (V - 1)\sigma^2_{\mathrm{off},v}
    + \frac{V - 1}{V^2}\Delta_v^2
  = (V - 1)\sigma^2_{\mathrm{off},v} + \frac{V - 1}{V}\Delta_v^2.
\]
Summing over $v \in [V]$ and using
$\frac{1}{V}\sum_v \Delta_v^2 = \Dbar^2(1 + \CVD(M))$ yields
\begin{equation}
  \label{eq:app-frob}
  \|\Mt\|_F^2 = (V - 1)\Dbar^2\bigl(V\,\VSR(M) + 1 + \CVD(M)\bigr).
\end{equation}
Dividing $(V - 1)\|\Mt\|_F^2$ by $(\tr\Mt)^2 = (V - 1)^2\Dbar^2$ gives
$\frac{V - 1}{\reff(\Mt)} = V\,\VSR(M) + 1 + \CVD(M)$, establishing the equality
in~\eqref{eq:law1}.

To prove $\reff(\Mt) \le \rank(\Mt)$ for arbitrary (possibly non-symmetric)
$\Mt$ of rank $r \ge 1$, let $P_{\mathrm{col}(\Mt)}$ be the orthogonal
projection onto $\mathrm{col}(\Mt)$. Then $P_{\mathrm{col}(\Mt)}\Mt = \Mt$,
$\|P_{\mathrm{col}(\Mt)}\|_F = \sqrt{r}$, and by Cauchy--Schwarz in the
Frobenius inner product,
\begin{equation}
  \label{eq:app-cs}
  \tr(\Mt) = \langle P_{\mathrm{col}(\Mt)}, \Mt \rangle_F
  \le \|P_{\mathrm{col}(\Mt)}\|_F\,\|\Mt\|_F = \sqrt{r}\,\|\Mt\|_F.
\end{equation}
Squaring gives $\reff(\Mt) \le r = \rank(\Mt) \le \min(h, \rank(U), V - 1)$,
yielding the inequality in~\eqref{eq:law1}.

\medskip
\noindent\textbf{Part (c).} Equality in the rank bound holds iff
$\rank(\Mt) = r_{\max}$ and equality holds in~\eqref{eq:app-cs}, i.e.,
$\Mt = \alpha P$ with $\alpha > 0$ and $P = P_{\mathrm{col}(\Mt)}$ of rank
$r_{\max}$. Since $\Pi\Mt = \Mt$, we have $\Pi P = P$, which by symmetry of $P$
is equivalent to $P\one = 0$. Writing $P = W^{\top}W$
($W \in \R^{r_{\max} \times V}$, $WW^{\top} = I_{r_{\max}}$),
$P\one = 0 \iff W\one = 0$ (a centered Parseval tight frame).
By~\eqref{eq:app-diag}, $\CVD(M) = 0 \iff P_{vv}$ is constant in
$v \iff P_{vv} = \tr(P)/V = r_{\max}/V$.

\medskip
\noindent\textbf{Part (d).} Substituting
$\VSR(M) = \frac{1}{V}\bigl(\frac{V - 1}{\reff(\Mt)} - 1 - \CVD(M)\bigr)$
from~\eqref{eq:law1} yields
\[
  \frac{1}{k}\CVD(M) + \frac{k - 1}{k}\VSR(M)
  = \frac{k - 1}{kV}\biggl(\frac{V - 1}{\reff(\Mt)} - 1\biggr)
    + \frac{V - k + 1}{kV}\CVD(M),
\]
where $V - k + 1 \ge 1 > 0$ for all $k \le V$. Under without-replacement
sampling of a uniform $k$-subset $S \subset [V]$ and $v \sim \Unif(S)$
($V \ge 3$), the finite-population variance of
$z_v(S) = \frac{1}{\sqrt{k}}\sum_{w \in S}(M_{wv} - \bar{M}_{\mathrm{off},v})$ conditioned on
$v$ is $\frac{k-1}{k}\frac{V-k}{V-2}\sigma^2_{\mathrm{off},v}$, so the law of total variance
gives
\begin{align*}
  \frac{\Var_{S, v \in S}(z_v(S))}{\Dbar^2}
  &= \frac{1}{k}\CVD(M) + \frac{k - 1}{k}\frac{V - k}{V - 2}\VSR(M) \\
  &= \frac{k - 1}{kV}\frac{V - k}{V - 2}\biggl(\frac{V - 1}{\reff(\Mt)} - 1\biggr)
    + \frac{V(V - 2) - (k - 1)(V - k)}{kV(V - 2)}\CVD(M),
\end{align*}
where $V(V - 2) - (k - 1)(V - k) > 0$ for all $2 \le k \le V$, $V \ge 3$.

\medskip
\noindent\textbf{Part (e).} For $Q = K = I_d$, $\Mt = \Pi U^{\top}U$ has
$\tr(\Mt) = \tr(\Pi U^{\top}U\Pi) = V\tr(\Sigma) > 0$. Writing
$I_V = \Pi + (I_V - \Pi)$, the terms $\Pi U^{\top}U\Pi$ and
$\Pi U^{\top}U(I_V - \Pi)$ are Frobenius-orthogonal since
$\Pi(I_V - \Pi) = 0$. Moreover $\|\Pi U^{\top}U\Pi\|_F^2 = V^2\|\Sigma\|_F^2$,
while $\Pi U^{\top}U(I_V - \Pi) = ((U\Pi)^{\top}\bar{u})\one^{\top}$ has squared
Frobenius norm $V\|(U\Pi)^{\top}\bar{u}\|_2^2 = V^2\bar{u}^{\top}\Sigma\bar{u}$.
Dividing $\|\Mt\|_F^2 = V^2(\|\Sigma\|_F^2 + \bar{u}^{\top}\Sigma\bar{u})$ by
$(\tr\Mt)^2 = V^2(\tr\Sigma)^2$ gives~\eqref{eq:law1e}.
\end{proof}

\begin{proof}[Proof of \Cref{cor:multihead}]
Since $\sum_{j=1}^{H}|V_j| \ge V$, by pigeonhole some head $j^{*}$ satisfies
$|V_{j^*}| \ge \lceil V/H \rceil \ge 2$. Applying \Cref{thm:law1}(b) to
$M^{(j^*)}|_{V_{j^*}}$ gives
\[
  |V_{j^*}|\,\VSR\Bigl(M^{(j^*)}|_{V_{j^*}}\Bigr)
  + \CVD\Bigl(M^{(j^*)}|_{V_{j^*}}\Bigr)
  \ge \frac{|V_{j^*}| - 1}{h} - 1 \ge \frac{V/H - 1}{h} - 1 = \frac{V - H}{d} - 1.
\]
Non-negativity of the left-hand side forces $V \le d + H$ to vanish. If a sink
dimension lowers the token-matching rank to $h - 1$ ($h \ge 2$), replacing $h$
by $h - 1$ gives $\frac{V - H}{d - H} - 1 \le 0 \iff V \le d$.
\end{proof}

\subsection{Proof of \texorpdfstring{\Cref{prop:depth}}{Proposition 3.12} (Depth-\texorpdfstring{$L$}{L} invariance and peeling)}
\label{app:depth}

\begin{proof}[Proof of \Cref{prop:depth}]
\textbf{Part 1.} For distinct $S, S' \in \mathcal{S}_k$, the open balls
$B_2^d(t_S, \epsilon)$ and $B_2^d(t_{S'}, \epsilon)$ are disjoint (any $x$ in
their intersection would force $S = D_L(x) = S'$) and all lie inside
$B_2^d(1 + \epsilon)$. Comparing Lebesgue volumes gives
$\binom{n}{k}\epsilon^d \le (1 + \epsilon)^d$; using
$\binom{n}{k} \ge (n/k)^k$ and taking logarithms yields
$d \ge k\ln(n/k)/\ln(1 + 1/\epsilon)$ independently of $L$.

\medskip
\noindent\textbf{Part 2.} Layerwise persistence of Law~I is immediate from
\Cref{thm:law1}. If at most $\Hact$ heads per layer each extract at most one
state $w_{\ell,j} \in S$, then $k = |S| \le \sum_{\ell=1}^{L}|E_{\ell}| \le L\Hact$,
giving $L \ge \lceil k/\Hact \rceil$. For constructive achievability under
$\mu < \frac{1}{2k - 1}$, induct on $\ell \in \{1, \dots, k\}$ with
$r^{(\ell-1)} = \sum_{v \in S_{\ell}} u_v$ ($|S_{\ell}| = k - \ell + 1$): every
$v \in S_{\ell}$ satisfies $u_v^{\top}r^{(\ell-1)} \ge 1 - (|S_{\ell}| - 1)\mu$,
whereas every $w \notin S_{\ell}$ satisfies
$u_w^{\top}r^{(\ell-1)} \le |S_{\ell}|\mu$. Since
$1 - (2|S_{\ell}| - 1)\mu \ge 1 - (2k - 1)\mu > 0$, argmax selection picks
$w_{\ell} \in S_{\ell}$, and subtracting $u_{w_{\ell}}$ via
$V^{(\ell)}_{\mathrm{val}} = -I_d$ reduces $|S_{\ell}|$ by 1 per layer until $S$
is exhausted at $L = k$.
\end{proof}

\subsection{Proof of \texorpdfstring{\Cref{thm:law2a}}{Theorem 3.6} (Law II-A: direct spherical participation ratio)}
\label{app:law2a}

\begin{lemma}[Two-sided spherical MGF bound]
\label{lem:mgf}
Let $u \sim \Unif(\Sph)$, $e \in \Sph$ be fixed, $x = \langle u, e \rangle$, and
$M_d(\lambda) := \E[e^{\lambda x}]$. For all $d \ge 1$ and $\lambda \in \R$,
\[
  \Bigl(1 - \frac{\lambda^4}{4d^3}\Bigr)e^{\lambda^2/(2d)}
  \;\le\; M_d(\lambda) \;\le\; e^{\lambda^2/(2d)}.
\]
\end{lemma}

\begin{proof}
Since $\E[x^{2j+1}] = 0$ and $\E[x^{2j}] = (2j - 1)!!/\prod_{i=0}^{j-1}(d + 2i)$,
setting $z = \lambda^2/(2d)$ gives
$M_d(\lambda) = \sum_{j=0}^{\infty}\frac{z^j}{j!}\prod_{i=0}^{j-1}(1 + 2i/d)^{-1} \le e^z$.
For the lower bound,
$\prod_{i=0}^{j-1}(1 + 2i/d)^{-1} \ge \exp(-\frac{2}{d}\sum_{i=0}^{j-1}i) = \exp(-j(j-1)/d) \ge 1 - j(j-1)/d$,
so
$M_d(\lambda) \ge \sum_{j=0}^{\infty}\frac{z^j}{j!} - \frac{1}{d}\sum_{j=2}^{\infty}\frac{z^j}{(j-2)!} = (1 - z^2/d)e^z = (1 - \frac{\lambda^4}{4d^3})e^{\lambda^2/(2d)}$.
\end{proof}

\begin{proof}[Proof of \Cref{thm:law2a}]
Let $\rho = \|\Sigma_S\|_2/\sqrt{k}$ and
$X_v = \sum_{w \in [k] \setminus \{v\}}\langle u_v, u_w \rangle$, so
$\ell_v = (1 + X_v)/(\rho\sqrt{k})$. Setting $\alpha_s := s\sqrt{d/k}$,
$\hat{\alpha}_s := \alpha_s/\rho$, and
$\tilde{Z}_S(\gamma) := \frac{1}{k}\sum_{v=1}^{k}e^{\gamma X_v}$, shift
invariance of Softmax gives
$\keff/k = \tilde{Z}_S(\hat{\alpha}_c)^2/\tilde{Z}_S(\hat{\alpha}_{2c})$. By the
continuous mapping theorem, it suffices to show
$\tilde{Z}_S(\hat{\alpha}_s) \convp e^{s^2/2}$ for every fixed $s > 0$. Fix
$s > 0$ and write $\alpha = \alpha_s$, $\hat{\alpha} = \hat{\alpha}_s$.

\medskip
\noindent\textbf{Step 1 (Concentration of $\tilde{Z}_S(\alpha)$).}
Conditioned on $u_1$, the $k - 1$ inner products $\langle u_1, u_w \rangle$
($w \neq 1$) are i.i.d.\ with the law of $x = \langle u, e_1 \rangle$, so
$\E[\tilde{Z}_S(\alpha)] = M_d(\alpha)^{k-1}$. By \Cref{lem:mgf} and
$\alpha^2/d = s^2/k$,
\[
  \Bigl(1 - \frac{s^4}{4kd}\Bigr)e^{\frac{s^2}{2}(1 - 1/k)}
  \;\le\; \E[\tilde{Z}_S(\alpha)] \;\le\; e^{\frac{s^2}{2}(1 - 1/k)}
  \;\le\; e^{s^2/2}
\]
(using Bernoulli's inequality for $k^2 d \ge s^4/2$), so
$\E[\tilde{Z}_S(\alpha)] \to e^{s^2/2}$. For the second moment,
$\E[\tilde{Z}_S(\alpha)^2] = \frac{1}{k}M_d(2\alpha)^{k-1} + \frac{k-1}{k}\E[e^{\alpha(X_1 + X_2)}]$.
The diagonal term is $\le e^{2s^2}/k \to 0$. For the off-diagonal term, write
$r = \langle u_1, u_2 \rangle$, so $\|u_1 + u_2\|_2 = \sqrt{2(1 + r)}$ and
$X_1 + X_2 = 2r + \sum_{z=3}^{k}\langle u_1 + u_2, u_z \rangle$. Conditioning on
$(u_1, u_2)$ and applying the upper bound of \Cref{lem:mgf} twice yields
\begin{align*}
  \E[e^{\alpha(X_1 + X_2)}]
  &= \E_r\Bigl[e^{2\alpha r}\bigl(M_d(\alpha\sqrt{2(1 + r)})\bigr)^{k-2}\Bigr]
   \le \E_r\biggl[e^{2\alpha r}\exp\biggl(\frac{(k - 2)\alpha^2(1 + r)}{d}\biggr)\biggr] \\
  &= \exp\biggl(\frac{(k - 2)\alpha^2}{d}\biggr)
     M_d\biggl(2\alpha + \frac{(k - 2)\alpha^2}{d}\biggr)
   \le \exp\biggl(\frac{(k - 2)\alpha^2}{d}
     + \frac{1}{2d}\biggl(2\alpha + \frac{(k - 2)\alpha^2}{d}\biggr)^2\biggr).
\end{align*}
Substituting $\alpha^2/d = s^2/k$ cancels $-2s^2/k$ and $+2s^2/k$ identically:
\[
  \frac{(k - 2)\alpha^2}{d} + \frac{2\alpha^2}{d} + \frac{2(k - 2)\alpha^3}{d^2}
  + \frac{(k - 2)^2\alpha^4}{2d^3}
  \;\le\; s^2 + \frac{2s^3}{\sqrt{kd}} + \frac{s^4}{2d}.
\]
Thus $\Var(\tilde{Z}_S(\alpha)) \to 0$ as $k, d \to \infty$ (with no relative
rate condition), so $\tilde{Z}_S(\alpha) \convp e^{s^2/2}$ by Chebyshev's
inequality.

\medskip
\noindent\textbf{Step 2 (Random-norm perturbation).} Since $\E[\rho^2] = 1$ and
$\Var(\rho^2) = 2(k - 1)/(kd) \le 2/d$, the event
$\mathcal{E}_d = \{|\rho^2 - 1| \le d^{-1/4}\}$ satisfies
$\Prob(\mathcal{E}_d^c) \le 2/\sqrt{d}$ ($d \ge 16$). On $\mathcal{E}_d$,
$|1/\rho - 1| < d^{-1/4}$ and $1/\rho < 2$, so by the mean value theorem
$|\tilde{Z}_S(\hat{\alpha}) - \tilde{Z}_S(\alpha)| \le d^{-1/4}W_k$ with
$W_k = \frac{1}{k}\sum_{v=1}^{k}\alpha|X_v|e^{2\alpha|X_v|}$. By symmetry,
Cauchy--Schwarz, and \Cref{lem:mgf},
\[
  \E[W_k] \le \sqrt{\alpha^2\tfrac{k-1}{d}}\sqrt{2M_d(4\alpha)^{k-1}}
  \le \sqrt{2}\,s e^{4s^2}.
\]
Markov's inequality gives
$\Prob(|\tilde{Z}_S(\hat{\alpha}) - \tilde{Z}_S(\alpha)| > \varepsilon)
\le 2/\sqrt{d} + \sqrt{2}\,s e^{4s^2}/(\varepsilon d^{1/4}) \to 0$, completing
the proof.
\end{proof}

\subsection{Proof of \texorpdfstring{\Cref{thm:law2b}}{Theorem 3.7} (Law II-B: bilinear head condensation phase window)}
\label{app:law2b}

Decompose $\Mdc = \Dbar\Pi + E$, where $E\one = 0$, $\one^{\top}E = 0$, and
$\tr(E) = 0$. Since $\langle \Pi, E \rangle_F = \tr(E) = 0$ and
$\tr(\Mdc) = (V - 1)\Dbar$, Pythagoras yields
\begin{equation}
  \label{eq:app-E}
  \|E\|_F^2 = \|\Mdc\|_F^2 - (V - 1)\Dbar^2
  = (V - 1)\Dbar^2\biggl(\frac{V - 1}{\reff(\Mdc)} - 1\biggr).
\end{equation}

\begin{lemma}[Exact within-$S$ spectral variance lower bound]
\label{lem:varfloor}
For $\Mdc = \Pi M \Pi$ ($\Dbar > 0$, $V \ge 5$, $3 \le k \le (V + 1)/2$), with
$c_{k,V} = \frac{(k-2)(V-k)(V-1)}{k(V-2)(V-3)} \in [\frac{1}{6}, 1]$,
\[
  \smem^2 := \E_S[\hat{\sigma}_S^2] \;\ge\;
  c_{k,V}\,\frac{k - 1}{kV}\biggl(\frac{V - 1}{\reff(\Mdc)} - 1\biggr), \qquad
  \E[\bar{s}_S - \bar{s}_N] = \frac{1}{\sqrt{k}}, \qquad
  \Var(\bar{s}_S - \bar{s}_N) \le 24\smem^2.
\]
\end{lemma}

\begin{proof}
Decompose $E = E_{\mathrm{diag}} + E_{\mathrm{skew}} + E_{\mathrm{sym},0}$
orthogonally in Frobenius inner product:
$E_{\mathrm{skew}} = \frac{1}{2}(E - E^{\top})$,
$(E_{\mathrm{diag}})_{ww} = d_w := E_{ww}$ and
$(E_{\mathrm{diag}})_{wv} = -(d_w + d_v)/(V - 2)$ for $w \neq v$, and
$E_{\mathrm{sym},0} = \frac{1}{2}(E + E^{\top}) - E_{\mathrm{diag}}$
(symmetric, doubly centered, zero diagonal). Writing
$y_w = \sum_{v \in S}E_{wv}$, we have
$\hat{\sigma}_S^2 = \frac{1}{2k^3\Dbar^2}\sum_{w \neq w' \in S}(y_w - y_{w'})^2$.
Conditioned on $\{w, w'\} \subset S$, evaluating
$\E[(y_w - y_{w'})^2 \mid w, w' \in S]$ via finite-population
without-replacement sampling of $S \setminus \{w, w'\}$ from
$[V] \setminus \{w, w'\}$ gives three pairwise orthogonal contributions:
\[
  \Dbar^2\smem^2 = \lambda_{\mathrm{sym}}\|E_{\mathrm{sym},0}\|_F^2
  + \lambda_{\mathrm{skew}}\|E_{\mathrm{skew}}\|_F^2
  + \lambda_{\mathrm{diag}}\|E_{\mathrm{diag}}\|_F^2,
\]
with $\lambda_{\mathrm{sym}} = \frac{(k-1)(k-2)(V-k)}{k^2V(V-2)(V-3)}$,
$\lambda_{\mathrm{skew}} = \frac{(k-1)(V-k)}{kV(V-1)(V-2)}$, and
$\lambda_{\mathrm{diag}} = \frac{(k-1)(V-k)^2}{k^2V(V-1)(V-2)}$. For
$3 \le k \le (V + 1)/2$, direct algebra shows
$\lambda_{\mathrm{sym}} \le \min(\lambda_{\mathrm{skew}}, \lambda_{\mathrm{diag}})$,
whence $\Dbar^2\smem^2 \ge \lambda_{\mathrm{sym}}\|E\|_F^2$.
Substituting~\eqref{eq:app-E} gives the variance lower bound; moreover
$c_{k,V} \ge \frac{1}{6}$ implies
$\smem^2 \ge \frac{1}{9}\frac{\|E\|_F^2}{V(V-1)\Dbar^2}$. Finally,
$\E[\bar{s}_S - \bar{s}_N] = \frac{V - k}{V\sqrt{k}} - (-\frac{k}{V\sqrt{k}}) = \frac{1}{\sqrt{k}}$,
while
$\E[\sum_{w=1}^{V}\xi_w^2] = \frac{V - k}{V(V - 1)\Dbar^2}\|E\|_F^2$ implies
$\E[\bar{\xi}_S^2] \le 3\smem^2$ and $\E[\bar{\xi}_N^2] \le 9\smem^2$, giving
$\Var(\bar{s}_S - \bar{s}_N) \le 2(3 + 9)\smem^2 = 24\smem^2$.
\end{proof}

\begin{lemma}[Deterministic Softmax condensation bounds]
\label{lem:softmax}
Let $x_1, \dots, x_k \in \R$ have mean $\bar{x}$, variance $\hat{\sigma}^2 > 0$,
kurtosis $\hat{\kappa} = \frac{1}{k}\sum_v(x_v - \bar{x})^4/\hat{\sigma}^4$, and
$\keff(\gamma) = (\sum_v e^{\gamma x_v})^2/\sum_v e^{2\gamma x_v}$.
\begin{enumerate}[label=\arabic*.,leftmargin=*]
  \item If $|\{v : x_v > a\}| \le pk$ and $|\{v : x_v \ge b\}| \ge \alpha k$
    ($a < b$), then
    $\sqrt{\keff(\gamma)/k} \le \sqrt{p} + \alpha^{-1/2}e^{-\gamma(b - a)}$. In
    particular, $p \le \frac{1}{4e}$ and $\keff(\gamma) \ge k/e$ imply
    $\gamma \le \ln(2\sqrt{e/\alpha})/(b - a)$.
  \item If $\keff(\gamma) \ge (1 - \frac{1}{64\hat{\kappa}})k$, then
    $\gamma\hat{\sigma} \le 2\sqrt{\hat{\kappa}}\ln(256\hat{\kappa}^{3/2})$.
\end{enumerate}
\end{lemma}

\begin{proof}
(1) Split $Z(\gamma)$ on $A = \{x_v > a\}$ (by Cauchy--Schwarz,
$\le \sqrt{pk\,Z(2\gamma)}$) and $B = \{x_v \le a\}$ ($\le ke^{\gamma a}$), while
$Z(2\gamma) \ge \alpha ke^{2\gamma b}$; dividing by $\sqrt{kZ(2\gamma)}$ yields
the claim. (2) Normalize $\bar{x} = 0$, $\hat{\sigma} = 1$, and let
$X \sim \Unif(\{x_v\})$. H\"older's inequality $(3/2, 3)$ gives
$\E[|X|] \ge \hat{\kappa}^{-1/2}$, so
$\E[X_{+}] = \E[X_{-}] \ge \frac{1}{2\sqrt{\hat{\kappa}}}$. By Paley--Zygmund,
both $\Prob(X \ge \frac{1}{4\sqrt{\hat{\kappa}}})$ and
$\Prob(X \le -\frac{1}{4\sqrt{\hat{\kappa}}})$ are
$\ge \frac{1}{16\hat{\kappa}}$. Applying Part~(1) with
$a = -\frac{1}{4\sqrt{\hat{\kappa}}}$, $b = +\frac{1}{4\sqrt{\hat{\kappa}}}$,
$p = 1 - \frac{1}{16\hat{\kappa}}$, and $\alpha = \frac{1}{16\hat{\kappa}}$
yields
$\sqrt{\keff(\gamma)/k} \le 1 - \frac{1}{32\hat{\kappa}} + 4\sqrt{\hat{\kappa}}e^{-\gamma/(2\sqrt{\hat{\kappa}})}$,
whose contrapositive gives the bound.
\end{proof}

\begin{proof}[Proof of \Cref{thm:law2b}]
Write $\gamma = \beta\Dbar$ and
$\mathcal{A} = \{q \le \varepsilon \text{ and } \keff \ge \theta k\}$
($\Prob(\mathcal{A}) \ge 1 - \delta$).

\medskip
\noindent\textbf{(b) Condensation upper bound.} The variance floor is
\Cref{lem:varfloor}. In regime (i), Paley--Zygmund gives
$\Prob(\hat{\sigma}_S^2 \ge \frac{1}{2}\smem^2) \ge \frac{1}{4K}$ and Markov
gives $\Prob(\hat{\mu}_4(S) > 8K^2\smem^4) \le \frac{1}{8K}$, so their
intersection $\mathcal{G}$ has $\Prob(\mathcal{G}) \ge \frac{1}{8K} > \delta$.
On any $(C, S) \in \mathcal{A} \cap \mathcal{G}$,
$\hat{\sigma}_S \ge \smem/\sqrt{2}$ and $\hat{\kappa}_S \le 32K^2$;
\Cref{lem:softmax}(2) yields $\gamma \le \Ccond(K)/\smem$. Regime (ii) follows
identically from \Cref{lem:softmax}(1) on the nonempty intersection of
$\mathcal{A}$ with the quantile-separation event.

\medskip
\noindent\textbf{(a) Filtering lower bound.} On any realization with
$q \le \varepsilon$, $\KL(\acond \,\|\, \Unif(S)) \ge 0$ and Cauchy--Schwarz give
$\ln(Z_S/k) \le \gamma\bar{s}_S + \gamma\sqrt{k/\keff}\,\hat{\sigma}_S$, while
Jensen gives $\ln(Z_N/(n - k)) \ge \gamma\bar{s}_N$. Subtracting yields
$\Lambda' \le \gamma(\bar{s}_S - \bar{s}_N + \sqrt{k/\keff}\,\hat{\sigma}_S)$. By
Markov and Chebyshev (using \Cref{lem:varfloor}),
$\Prob(\hat{\sigma}_S > 2\smem) \le \frac{1}{4}$ and
$\Prob(\bar{s}_S - \bar{s}_N > k^{-1/2} + 10\smem) \le \frac{1}{4}$. Since
$\delta < \frac{1}{2}$, intersecting with $\mathcal{A}$ is nonempty; evaluating
on a point therein and substituting $\gamma\smem \le \Ccond$ from (b) gives
$\Lambda' \le \gamma/\sqrt{k} + C_2$.

\medskip
\noindent\textbf{(c) Closing window.} Squaring
$\sqrt{k}(\Lambda' - C_2) \le \gamma \le \Ccond/\smem$ and substituting the
variance floor from (b) yields~\eqref{eq:window}.
\end{proof}

\subsection{Proof of \texorpdfstring{\Cref{lem:bridge}}{Lemma 3.9}, \texorpdfstring{\Cref{thm:law3}}{Theorem 3.10} (Law III), and \texorpdfstring{\Cref{cor:wd}}{Corollary 3.11}}
\label{app:law3}

\begin{proof}[Proof of \Cref{lem:bridge}]
By linearity of $y(\beta)$,
$\langle w_{y^{\star}} - w_{y'}, y(\beta) \rangle = \gamma_{y'} + (\alpha_{y'} - \gamma_{y'})(1 - q(\beta))$
for all $y' \neq y^{\star}$. Hence $\LCE(\beta) = \Phi(1 - q(\beta))$ where
$\Phi(p) = \log\bigl(1 + \sum_{y' \neq y^{\star}}\exp(-\gamma_{y'} - (\alpha_{y'} - \gamma_{y'})p)\bigr)$
is $C^{\infty}$ with $\Phi'(p) < 0$ since
$\alpha_{y'} - \gamma_{y'} \ge \alpha_{y'} > 0$.
\end{proof}

\begin{proof}[Proof of \Cref{thm:law3}]
\textbf{Part 1.} Direct differentiation gives
$da_w/d\beta = a_w(s_w - \E_{a(\beta)}[s])$, and summing over $v \in S$ yields
$d(1 - q)/d\beta = q(1 - q)g(\beta)$, whence
$\mathcal{L}'(\beta) = \Phi'(1 - q)\,q(1 - q)\,g(\beta)$. Because
$\frac{d}{d\beta}\E_{a(\cdot|S)}[s_v] = \Var_{a(\cdot|S)}(s_v) \ge 0$ and
$\lim_{\beta \to \infty}\E_{a(\cdot|S)}[s_v] = s_{(1)} > s^{\max}_{C \setminus S} \ge \E_{a(\cdot|C \setminus S)}[s_w]$,
there exists $\beta_1 < \infty$ with $g(\beta) > 0$ for all $\beta \ge \beta_1$,
so $\beta_{\mathrm{crit}} \le \beta_1 < \infty$. For $\beta(0) \in \mathcal{B}$,
$\dot{\beta}(t) = -\mathcal{L}'(\beta(t)) > 0$ is uniformly bounded above by
$\frac{1}{4}\sup_{p \in [1 - q(\beta(0)), 1]}|\Phi'(p)|(\max s - \min s)$,
ensuring global existence and strict monotonic divergence
$\beta(t) \to +\infty$ (if $\beta(t) \to \beta_{\infty} < \infty$, compactness
of $[\beta(0), \beta_{\infty}] \subset \mathcal{B}$ gives a positive lower bound
on $\dot{\beta}$, contradiction). Consequently
$q(\beta) \le (n - k)e^{-\beta\Delta_{\max}} \to 0$.

In the orthogonal regime ($\VSR(M) = \CVD(M) = 0$), $s_v \equiv \bar{s}_S$ for
all $v \in S$ and $s_w = \bar{s}_S - \Dbar/\sqrt{k}$ for $w \in C \setminus S$,
so $g(\beta) \equiv \Dbar/\sqrt{k} > 0$, $\mathcal{B} = \R$, and
$\keff(\beta(t)) \equiv k$. In the non-orthogonal regime with unique maximizer
$s_{(1)}$ ($\delta_S = s_{(1)} - s_{(2)} > 0$), factoring $e^{\beta s_{(1)}}$
yields
\[
  1 \;\le\; \keff(\beta)
  = \frac{\bigl(1 + \sum_{j=2}^{k}e^{-\beta(s_{(1)} - s_{(j)})}\bigr)^2}
         {1 + \sum_{j=2}^{k}e^{-2\beta(s_{(1)} - s_{(j)})}}
  \;\le\; \bigl(1 + (k - 1)e^{-\beta\delta_S}\bigr)^2 \;\longrightarrow\; 1.
\]

\medskip
\noindent\textbf{Part 2.} Writing $a_v = (1 - q)\acond_v$ gives
$\Lfront(\beta) = \log k - \log(1 - q(\beta)) + \KL(\Unif(S) \,\|\, \acond(\beta)) = \log Z(\beta) - \beta\bar{s}_S$,
with
$\Lfront'(\beta) = \E_{a(\beta)}[s] - \bar{s}_S = (1 - q)(\E_{a(\cdot|S)}[s_v] - \bar{s}_S) - q(\bar{s}_S - \E_{a(\cdot|C \setminus S)}[s_w])$
and $\Lfront''(\beta) = \Var_{a(\beta)}(s) > 0$. In the orthogonal regime,
$\Lfront'(\beta) < 0$ everywhere, so $\beta(t) \to +\infty$ with $q \to 0$,
$\keff \equiv k$. When $\Var_S(s_v) > 0$ and $\bar{s}_S > \bar{s}_C$,
$\Lfront'(0) = \bar{s}_C - \bar{s}_S < 0$ while
$\lim_{\beta \to +\infty}\Lfront'(\beta) \ge s_{(1)} - \bar{s}_S > 0$ and
$\lim_{\beta \to -\infty}\Lfront'(\beta) \le s_{(k)} - \bar{s}_S < 0$. By strict
convexity, there is a unique global minimizer $\beta^{\star} \in (0, \infty)$.
Since $\frac{d}{d\beta}\E_{a(\cdot|S)}[s_v] = \Var_{a(\cdot|S)}(s_v) > 0$,
$\beta^{\star} > 0$ implies $\E_{a(\cdot|S)}[s_v]\big|_{\beta^{\star}} - \bar{s}_S > 0$;
setting $\Lfront'(\beta^{\star}) = 0$ forces
$\bar{s}_S - \E_{a(\cdot|C \setminus S)}[s_w]\big|_{\beta^{\star}} > 0$ and
gives~\eqref{eq:pareto}.
\end{proof}

\begin{proof}[Proof of \Cref{cor:wd}]
Since $|\mathcal{L}'(\beta)| \le O(e^{-\beta\Delta_{\max}}) \to 0$ as
$\beta \to \infty$ while $\lambda\beta \to \infty$,
$[\beta(0), \beta_{\max}(\lambda)]$ is forward-invariant for
$0 < \lambda \le -\mathcal{L}'(\beta(0))/\beta(0)$, giving convergence to a
finite $\beta^{\star}(\lambda)$ with
$\lambda\beta^{\star}(\lambda) = -\mathcal{L}'(\beta^{\star}(\lambda))$. Any
bounded subsequence as $\lambda \to 0^{+}$ contradicts
$-\mathcal{L}'(\bar{\beta}) > 0$ on $\mathcal{B}$, so
$\beta^{\star}(\lambda) \to +\infty$. Finally,
$\frac{1 - q}{q} \le ke^{\beta\Delta_{\max}}$ implies that
$q(\beta^{\star}(\lambda)) \le \varepsilon < \frac{1}{k+1}$ forces
$\beta^{\star}(\lambda) \ge \frac{1}{\Delta_{\max}}\log\frac{1 - \varepsilon}{k\varepsilon}$,
which substituted into Part~1(c) yields the collapse bound.
\end{proof}